\documentclass[10pt,twocolumn,letterpaper]{article}
\usepackage{cvpr}
\usepackage{amsmath,amssymb,booktabs,multirow,tabularx,array}
\usepackage{microtype}
\definecolor{cvprblue}{rgb}{0.21,0.49,0.74}
\usepackage[pagebackref,breaklinks,colorlinks,allcolors=cvprblue]{hyperref}
\usepackage[capitalize]{cleveref}

\newcommand{\ind}{\mathbb{1}}
\newcommand{\ZImage}{Z-Image-Turbo}
\newcommand{\QImage}{Qwen-Image-2.1-Turbo}
\newcommand{\Captioner}{Qwen3.8-27B}
\newcolumntype{Y}{>{\raggedright\arraybackslash}X}

\def\confName{CVPR}
\def\confYear{2027}
\title{Beyond Source Agreement: Tracing Facts in Multimodal Telephone Games}
\author{%
Mengni Zhou\textsuperscript{1} \quad Rui Zhang\textsuperscript{1} \quad
Xinyi Mao\textsuperscript{1} \quad Jie Xiang\textsuperscript{2} \quad
Rui Cao\textsuperscript{1,*} \quad Fangxin Shang\textsuperscript{3,*}\\[3pt]
\normalsize\textsuperscript{1}College of Software, Taiyuan University of Technology, Taiyuan, China\\
\normalsize\textsuperscript{2}College of Computer Science and Technology (College of Data Science),\\
\normalsize Taiyuan University of Technology, Taiyuan, China\\
\normalsize\textsuperscript{3}AI Lab, Qifu Technology, Beijing, China}
\begin{document}
\maketitle
\begingroup
\renewcommand{\thefootnote}{*}
\footnotetext{Corresponding authors.}
\endgroup
\begin{abstract}
Repeated image captioning and text-to-image generation form a multimodal telephone
game in which objects, attributes and relations pass between representations.
Source-referenced scores quantify divergence, but do not identify how a currently
supported fact reached that outcome. It may have remained explicit, been
reconstructed after a caption evidence gap, or replaced a conflicting input value.
We introduce a fact-level protocol that follows fixed semantic targets through
long chains, comparing each output separately with the original source and the
readable evidence in its immediate input. Across three scene cohorts, 479
trajectories and 20 round trips, the protocol identifies source-aligned outputs
following both evidence gaps and explicit contradictions. Context-conditioned
detail analysis shows why these paths matter: a caption can retain the scene
context without establishing a detail, and the next image can either recover the
source value or contradict it. Matched embedding analysis provides a complementary
view: when both readers detect a loss of support for the same fact, family-equal
conditional shares with nondecreasing raw source cosine range from 64.7\% to 100\%
across affected source families. A TIFA-style endpoint QA control declines from
0.948 to 0.823 for Z-Image and from 0.938 to 0.802 for Qwen-Image between rounds
1 and 20, while remaining unable to distinguish continuous support from later
reconstruction. Controlled checks further change a repair assessment: grounding
the intended object part reveals a benefit hidden by generic evaluation, while
input checks show that broader description comparisons need not manipulate the
omission they purport to repair. These results distinguish reconstruction success
from evidence continuity and motivate reporting source agreement, immediate-input
following and the actual target-fact change when assessing preservation and
repair.
\end{abstract}

\begin{figure}[t]
\centering
\includegraphics[width=.94\columnwidth]{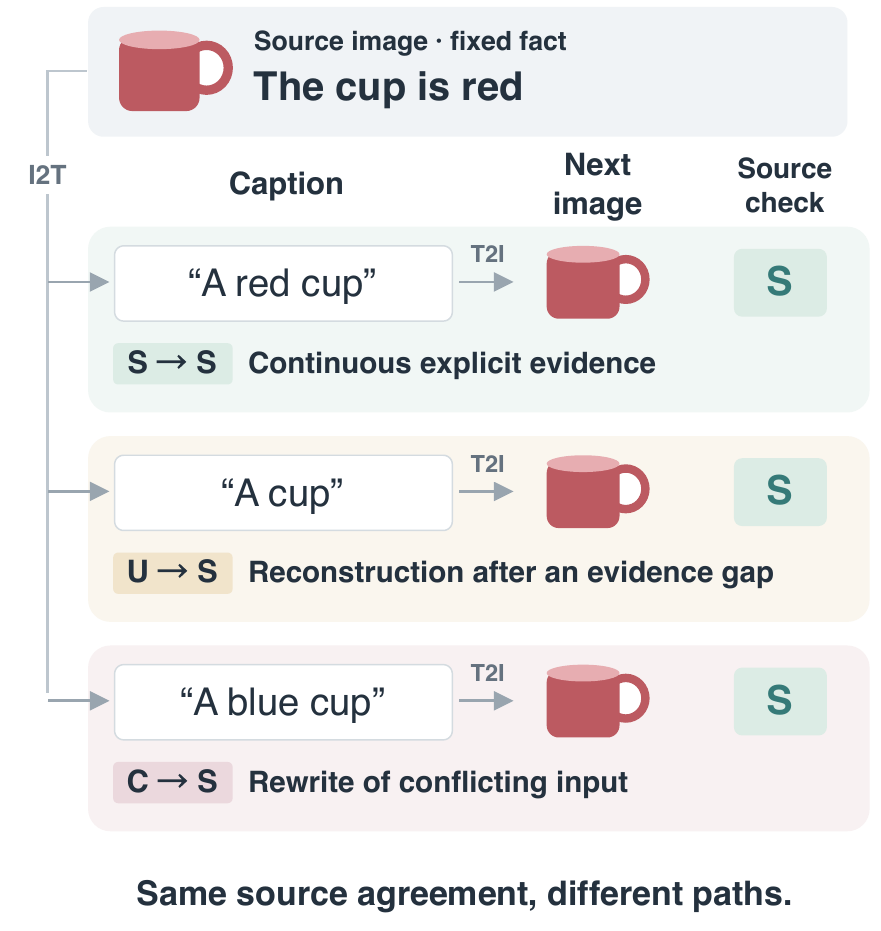}
\caption{Same source agreement, different transmission paths. Image-to-text
(I2T) captioning and text-to-image (T2I) generation form an image--caption--image
round trip. A fixed red-cup source leads to the same source-supported image through
three schematic caption histories: explicit support, insufficient color evidence,
or an explicit contradiction. Source/input comparisons distinguish these paths;
the middle caption's missing explicit color need not prevent useful reconstruction.
S, U and C denote supported, insufficient evidence and contradicted, respectively,
against the fixed color fact. This is a conceptual example, not measured rates.}
\label{fig:teaser}
\end{figure}

\section{Introduction}
Repeated image captioning and text-to-image generation form a multimodal telephone
game in which objects, attributes and relations pass between representations.
What does a source-correct reconstruction tell us about that transmission?
A source-aligned result demonstrates that the composed system generated the desired
content, but not which facts the caption established, which remained implicit, or
which were introduced by the next component. This distinction determines whether
an apparent recovery is evidence of reliable transmission and whether a score
change is evidence of successful repair.

Figure~\ref{fig:teaser} illustrates the distinction. We follow the same source facts
through alternating images and captions, retaining the evidence available at each
transition. A supported endpoint can follow continuous support, an intervening
evidence gap, or an explicit contradiction. Source and immediate-input comparisons
separate these paths; controlled tests then examine which transmission and repair
claims they support.

Prior work evaluates cyclic drift and source
consistency~\cite{telephone,xtc2026,zoomcap2026,captionreconstruction2026}, but
endpoint alignment alone does not reveal the evidence path. We therefore keep the
fact fixed and compare a blind reader's current answer separately with the source
and with the readable value in the actual input. This exposes supported returns
after a caption evidence gap and source-aligned rewrites of conflicting inputs
without assigning an internal error or complete information loss.

We ask: RQ1, what evidence histories underlie source agreement? RQ2, what does
insufficient caption evidence imply for reconstruction? RQ3, what changes when
repair is evaluated against the intended fact? We answer with a fixed-fact,
dual-reference protocol across three cohorts; controlled source-value contrasts;
target-grounded readings and input manipulation checks; and TIFA-style endpoint QA
as a complementary reference.

\begin{figure*}[t]
\centering
\includegraphics[width=.92\textwidth]{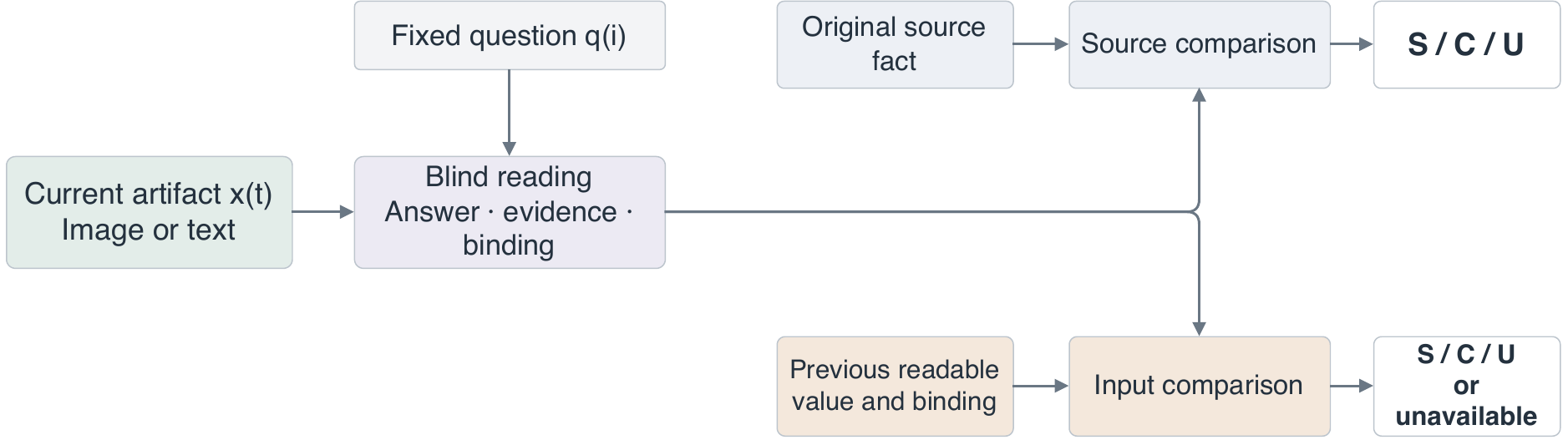}
\caption{One output, two reference comparisons. The current image or text is read
using a fixed question, without either reference answer. The recovered answer,
evidence and binding enter independent comparisons with the original source fact
and the readable value in the preceding artifact. Repeating this operation produces
the fact histories summarized in Figure~\ref{fig:teaser}.}
\label{fig:method}
\end{figure*}
\section{Related Work}
\paragraph{Cyclic multimodal evaluation.}
Telephone Game evaluates repeated text--image conversion through Mean Cumulative
Drift (MCD), Multi-Generation GenEval (MGG), object constraints and property
persistence~\cite{telephone}. Saying the Unsaid uses concept co-occurrence and
substitutions to study multimodal preferences and concept-bridge
interventions~\cite{unsaid2025}; Hintze et al.\ study convergence in long
generation loops~\cite{hintze2026}. UniCycle and semantic closed-loop evaluation
further connect understanding with generation~\cite{unicorn2026,sgu}. We instead
examine the evidence history of a fixed fact through transitions whose inputs no
longer establish the source value.

\paragraph{Fact-level assessment.}
Text-to-Image Faithfulness (TIFA) and Davidsonian Scene Graph (DSG) decompose
generation requirements into questions, with DSG modeling their
dependencies~\cite{tifa,dsg}. GenEval evaluates object properties~\cite{geneval};
Question-Centric Text-to-Image Benchmark (QC-T2I-Bench) retains question-level
evidence for compositional diagnosis and routing~\cite{qct2i2026}. The Cross-Task
Consistency benchmark (XTC-Bench) distinguishes cross-task agreement from
accuracy, and FactCycle checks caption-derived claims against source and
reconstruction anchors~\cite{xtc2026,zoomcap2026}. Our fixed-fact histories
additionally retain source targets absent from later captions and compare each
output with its actual input.

\paragraph{Caption utility and interventions.}
Reconstruction-based caption evaluation measures downstream semantic equivalence
and characterizes generator/judge dependence~\cite{captionreconstruction2026}.
CAPEval relates caption coverage and precision to downstream training
utility~\cite{capeval2026}. Questioning, Answering, and Captioning (QAC) gathers
question--answer evidence before captioning, while structured conditioning
organizes semantic/geometric interfaces~\cite{qac2024,textconditioning2026}. We
use input contrasts together with image/text outcomes when treating guided
descriptions as interventions.

\section{Tracing Fact Transmission}
\label{sec:method}
Figure~\ref{fig:method} summarizes the generation, observation and comparison
stages.

\subsection{Trajectories and artifact-grounded reading}
Let $G$ denote text-to-image (T2I) generation and $C$ image-to-text (I2T)
description. A text-first chain has $x_{2r-1}=G(x_{2r-2})$ and
$x_{2r}=C(x_{2r-1})$; image-first roles reverse. One round trip contains two
conversions. Prompts, components and native decoding settings stay fixed within a
trajectory; generation and evaluation are separate. For source $s$,
$F_s=\{f_i\}_{i=1}^{m_s}$ is a fixed set of entity--predicate--value facts with
questions $q_i$. Text-first eligibility depends on the actual text, not everything
visible in a paired photograph.

Reader $k$ sees only an artifact and neutral questions, yielding
\begin{equation}
 R_k(x_t,q_i)=(a^k_{i,t},o^k_{i,t},e^k_{i,t},z^k_{i,t}),
\end{equation}
where $a$ is a concrete answer, $o$ observability, $e$ supporting evidence and $z$
a reader-assigned entity token. Semantic IDs are replaced with opaque tokens;
source answers are excluded. A separate stateless comparator assigns support (S),
explicit contradiction (C) or insufficient evidence (U). Declared equivalences
resolve clear cases before residual model comparison. Raw readings, scope and
provenance remain available for inspection. Entity tokens are alignment aids, not
physical identity proofs; technical failures are not U.

The reading protocol separates directly established artifact evidence from
category-typical completion. U therefore denotes insufficient evidence under this
protocol, not an unusable caption or absence of all source-relevant information.
A category name can activate a typical appearance without stating each attribute,
so useful reconstruction may coexist with failed evidence continuity. Preserving
an unusual source value requires source-value contrasts, not an explicitness score.

\subsection{Source and immediate-input references}
Each output is judged against the fixed source and the readable value in its
actual input:
\begin{equation}
 y^k_{i,t}=D_k(f_i,R_k(x_t,q_i)),\qquad
 \ell^k_{i,t}=D_k(b^k_{i,t-1},R_k(x_t,q_i)).
\end{equation}
Here $b^k_{i,t-1}$ may differ from the source. If no appropriately bound input
value is established, $\ell=\varnothing$, distinct from U against an available
reference. Local comparison requests contain no source answers or aliases. For a
source-red cup, a blue input followed by blue has $(y,\ell)=(C,S)$; blue followed
by red has $(S,C)$. Actual interpretations also require checking the prior value
and binding.

Current support is
$K_t=m_s^{-1}\sum_i\ind[y_{i,t}=S]$. Observed prefix-complete support is
$P_t=m_s^{-1}\sum_i\prod_{j=1}^t\ind[y_{i,j}=S]$. Their difference records
support after an earlier non-S observation; it is a definitional summary, not an
information-theoretic recovery measure. All transitions retain C and U
separately, and same-modality comparisons span two conversions.

\subsection{Explicit-evidence histories}
The offline audit requires both full-coverage readers to agree, for $t\geq3$:
\begin{equation}
 E_{i,t}=\prod_{k=1}^2\ind[y^k_{i,t-2}=S,\ y^k_{i,t-1}=U,\ y^k_{i,t}=S,
 \ell^k_{i,t}=\varnothing].
\end{equation}
Endpoints share a modality. The denominator contains currently concordant-S facts
with complete paired observations. We report pooled counts and family-equal rates;
steps, facts and draws are not independent source units. Agreement does not make U
a proof of information absence: implicit context or unresolved referents can
remain.

\subsection{Controlled comparisons}
We use controlled inputs and repeated reads to relate explicit evidence to
reconstruction. Generator-conditioned outcomes do not isolate learned knowledge
from contextual cues. Minimal text pairs hold the context fixed and change one
source value; partial numbers and mixed colors remain explicit categories.

For an intervention, the input-level manipulation check compares whether the two
description conditions actually establish different evidence for the target fact.
The outcome predicate is then held fixed across conditions and observation
methods. In the binding analysis, support requires the target to be established,
the intended part to be resolved, and its readable color to match the declared
source-color family. This compares intervention benefit without substituting
readability for source support, at the tested checkpoint and draw coverage.

\section{Experiments}
\label{sec:experiments}
\subsection{Data, Systems and Evaluation}
\begin{table}[t]
\centering\small
\begin{tabular}{@{}lrrr@{}}
\toprule
Cohort & Starts & Families & Facts\\
\midrule
Benchmark Scenes &80&80&289\\
Anomalous Scenes &20&20&50\\
Captured Scenes &20&10&60\\
\bottomrule
\end{tabular}
\caption{Direction-specific starts and source-family groups. Two Captured Scenes
text facts are excluded from primary preservation interpretation: an unsupplied
color and an ambiguous count. Raw inputs, annotations and scores remain archived.}
\label{tab:cohorts}
\end{table}
\paragraph{Three source cohorts.}
Benchmark Scenes contains 40 starts per direction, balanced over Common Objects in
Context (COCO), Flickr30k, ADE20K and Descriptions of Connected and Contrasting
Images (DOCCI)~\cite{coco,flickr30k,ade20k,docci}. Text-first sources explicitly
supply the scored facts. Anomalous Scenes is curated from Commonsense Anomalies
in Visual Environments (CAVE)~\cite{cave2025}. Captured Scenes contains ten author-
photographed families, each with two directional starts. These cohorts test
coverage across source types; they are not matched causal treatments of typicality,
and author capture does not certify exclusion from model training.

\paragraph{Generation and version alignment.}
We fix \Captioner{} and compare \ZImage{} with \QImage{}, 20 round trips and two
repeats per start. Excluding one mixed-backend trajectory leaves 479 primary
trajectories and 19,160 generated artifacts across the three cohorts. Revised
source descriptions use their corresponding completed reruns in both fact and
embedding analysis. Native images of $1024^2$ and $2048^2$ are converted to RGB
$768^2$ before captioning and image QA. The fixed caption prompt requests
observable entities, counts, attributes, relations and text in 80--160 words, at
most 180, with temperature 0.2. API captioner seeds are not controlled. Natural
chains receive no fact questions, reference answers or evaluator feedback.

\paragraph{Measurements and review.}
MiniMax M3 and thinking-enabled DeepSeek-Flash independently supply 38,320
artifact-level assessments; Kimi's evaluator role is limited to development.
Repeats and time steps are aggregated within source families before family-equal
summaries and 1,000-resample bootstrap intervals. Source annotations were
author-reviewed. Transition evidence includes 99 discussed-consensus units, 24
targeted returns and a 114-window review across 80 families. This is aggregate
confirmation, not a new item-level label set; independent inter-rater agreement is
not estimated.

MCD uses the official MPNet text--text, DINO image--image and Contrastive
Language--Image Pre-training (CLIP) cross-modal functions on the same current
primary artifacts. Its four-view mean averages source similarities through the
reported round, with repeats nested in source families. Standard CLIP truncation
is retained. MGG uses the shared-predicate subset: 48 sources, 480 images and 960
reader alignments. Counting rules remain separate from QA accuracy.

\subsection{RQ1: What Histories Underlie Source Agreement?}
\label{sec:rq1}
\begin{table*}[t]
\centering\small
\begin{tabular}{@{}llrrr@{}}
\toprule
Cohort & Generator & Image fact support (\%) & Caption fact support (\%) & MCD\\
 & & mean [95\% CI] & mean [95\% CI] & mean [95\% CI]\\
\midrule
Benchmark Scenes & Z-Image & 74.6 [69.6, 79.0] & 62.4 [57.3, 67.3] & 0.474 [0.459, 0.488]\\
Benchmark Scenes & Qwen-Image & 69.3 [64.7, 73.7] & 55.5 [50.0, 60.3] & 0.451 [0.435, 0.468]\\
Anomalous Scenes & Z-Image & 38.5 [26.5, 51.2] & 26.5 [14.4, 39.6] & 0.421 [0.391, 0.451]\\
Anomalous Scenes & Qwen-Image & 41.0 [29.6, 53.3] & 22.9 [12.5, 35.2] & 0.397 [0.361, 0.431]\\
Captured Scenes & Z-Image & 59.0 [48.5, 70.2] & 46.2 [31.9, 60.0] & 0.499 [0.468, 0.526]\\
Captured Scenes & Qwen-Image & 58.5 [48.8, 69.4] & 47.5 [32.1, 62.1] & 0.485 [0.455, 0.513]\\
\bottomrule
\end{tabular}
\caption{Aligned 20-round results across all three cohorts. Every bracket is a
95\% family-level percentile-bootstrap interval (1,000 resamples of source
families, seed 20261108). Repeats, steps, starting directions and both evaluators
are aggregated within each source family before the family-equal mean and
bootstrap are computed; evaluator observations are therefore not treated as
independent samples. MCD uses the official four embedding mappings and the same
source-family-balanced trajectories. It measures similarity, not factual
accuracy. Both metrics use the same current artifact versions, including
completed reruns for revised source descriptions.}
\label{tab:three_cohort_results}
\end{table*}

\begin{table*}[t]
\centering\small
\setlength{\tabcolsep}{4pt}
\begin{tabular}{@{}llrrr@{}}
\toprule
Cohort & Generator &
\shortstack{Evidence gaps\\family-equal \% [95\% CI]\\positive/eligible families} &
\shortstack{Conflicting-input returns\\family-equal \% [95\% CI]\\positive/eligible families} &
\shortstack{Fact loss without cosine drop\\family-equal \% [95\% CI]\\positive/eligible families}\\
\midrule
Benchmark Scenes & Z-Image &
\shortstack{4.3 [2.8, 5.8]\\42/80 fam.} &
\shortstack{67.4 [50.7, 82.9]\\20/28 fam.} &
\shortstack{76.4 [65.3, 86.1]\\55/72 fam.}\\
Benchmark Scenes & Qwen-Image &
\shortstack{4.4 [2.7, 6.3]\\48/80 fam.} &
\shortstack{76.1 [60.6, 90.5]\\24/29 fam.} &
\shortstack{83.6 [75.3, 91.8]\\61/73 fam.}\\
Anomalous Scenes & Z-Image &
\shortstack{4.1 [1.6, 6.9]\\8/20 fam.} &
\shortstack{50.0 [21.4, 85.7]\\4/7 fam.} &
\shortstack{77.8 [55.6, 94.4]\\14/18 fam.}\\
Anomalous Scenes & Qwen-Image &
\shortstack{6.1 [1.3, 12.7]\\9/20 fam.} &
\shortstack{55.6 [22.2, 88.9]\\4/6 fam.} &
\shortstack{64.7 [41.2, 88.2]\\11/17 fam.}\\
Captured Scenes & Z-Image &
\shortstack{3.3 [1.2, 5.6]\\7/10 fam.} &
\shortstack{58.3 [16.7, 100.0]\\3/4 fam.} &
\shortstack{100.0 [100.0, 100.0]\\10/10 fam.}\\
Captured Scenes & Qwen-Image &
\shortstack{6.2 [1.6, 13.1]\\7/10 fam.} &
\shortstack{63.3 [42.8, 88.3]\\6/6 fam.} &
\shortstack{100.0 [100.0, 100.0]\\10/10 fam.}\\
\bottomrule
\end{tabular}
\caption{Concordant paths on the same current-version cohorts. Every percentage is
family-equal: observations are first aggregated within each source family,
families are then weighted equally, and brackets are 95\% percentile-bootstrap
intervals from 1,000 source-family resamples (seed 20261108). The second line
reports positive/eligible source families. Evidence-gap denominators are currently
supported image-fact observations with complete paired history; conflicting-input
opportunities require a source-C input followed by a source-S output, and returns
additionally require local C; the final column conditions on a same-fact support
loss detected by both readers and compares its raw source cosine with the
previous output in the same modality mapping. Raw observation and transition
counts remain archived as event-volume checks, not independent trials or human
error rates.}
\label{tab:three_cohort_paths}
\end{table*}

\begin{figure*}[t]
\centering
\includegraphics[width=\textwidth]{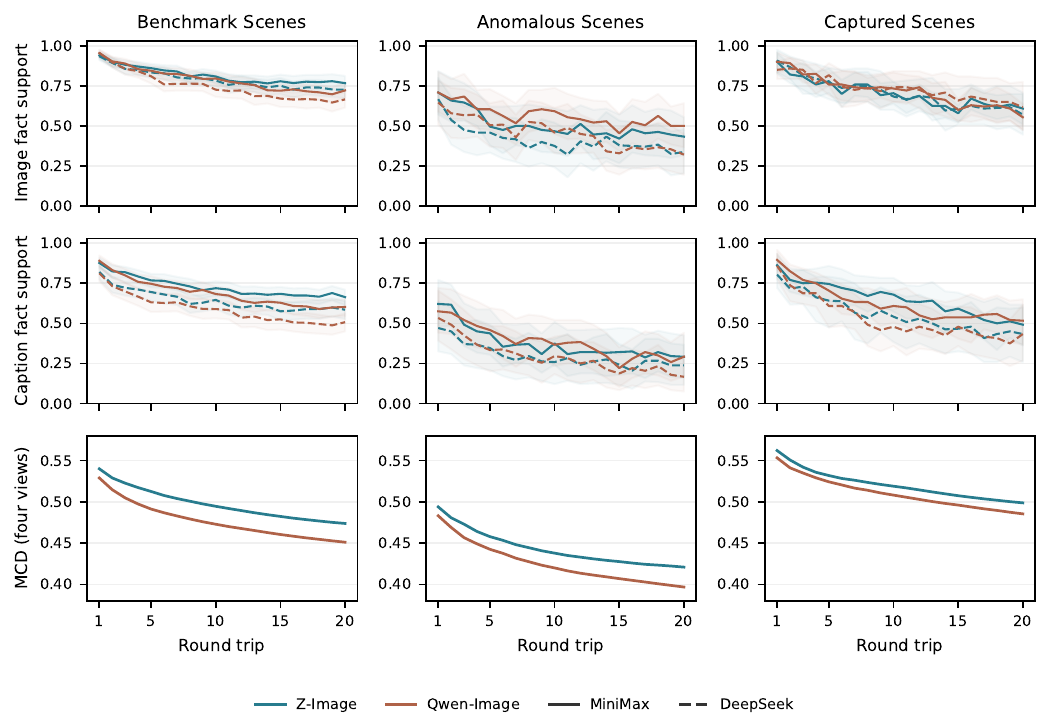}
\caption{Aligned 20-round measurements across the three cohorts. Top/middle:
source-fact support on generated images/captions, separately by evaluator, with
family-bootstrap bands. Rows pool both starting directions by output modality
within a round; direction-specific conversion-step curves are supplementary.
Bottom: cumulative four-view MCD on the same primary trajectories, with a common
vertical scale across cohorts. Evaluator line styles apply only to fact scores.
Similarity is not a factual accuracy percentage, and cumulative smoothing alone
is not evidence of a semantic mechanism.}
\label{fig:three_cohort_measurements}
\end{figure*}
Table~\ref{tab:three_cohort_results} and Figure~\ref{fig:three_cohort_measurements}
provide the common measurement base. At round 20, image fact support exceeds
caption fact support under both generators and evaluators in every cohort. This is
an artifact-grounded evidence difference: it is compatible with compact captions
whose omitted details a receiver can reconstruct. It does not isolate an
architecture effect or measure total information loss.

\paragraph{TIFA-style endpoint control.}
To relate this endpoint to an established faithfulness-style metric, we also ran
TIFA-style~\cite{tifa} automatic question answering on a 256-image Benchmark
subset. A fixed off-the-shelf LLM converted each complete source text into atomic
question-answer pairs, and BLIP-Large answered the questions from each generated
image. The image score is mean QA correctness, with one frozen question set per
source reused across both generators and repeats. This control tests endpoint
answerability; it does not recover the evidence history of a fact.

This control evaluates 32 images per generator-round at rounds 1, 5, 10 and 20.
Mean scores at these checkpoints are 0.9375, 0.8542, 0.8646 and 0.8021 for
Qwen-Image, and 0.9479, 0.8750, 0.8750 and 0.8229 for Z-Image. Z-Image is
1.0--2.1 percentage points higher at every checkpoint. The category profile is
uneven: counting accuracy is 0.4531 versus 0.9910 for location, showing that
aggregate QA is sensitive to question taxonomy and VQA limitations. These are
descriptive image-level results without family-level confidence intervals, and
their sample and predicate differ from Table~\ref{tab:three_cohort_results}. They
establish an endpoint drift signal, not continuous preservation, reconstruction
after U, or correction of conflicting input.

The explicit-evidence histories show how this difference appears within chains
(Table~\ref{tab:three_cohort_paths}). In Benchmark Scenes, image--text--image
$\mathrm{S}\!\to\!\mathrm{U}\!\to\!\mathrm{S}$ histories with unavailable input
references have family-equal rates of 4.3\% [95\% CI 2.8, 5.8] for Z-Image and
4.4\% [2.7, 6.3] for Qwen-Image in Benchmark Scenes, with 42/80 and 48/80
positive/eligible families. The corresponding rates are 4.1\% [1.6, 6.9] and
6.1\% [1.3, 12.7] in Anomalous Scenes, and 3.3\% [1.2, 5.6] and 6.2\% [1.6, 13.1]
in Captured Scenes. Only three reverse text--image--text histories meet the same
predicate. These are family-balanced conditional reader histories, not lost-and-
regenerated physical information; dependent event counts are retained in the
supplement as execution checks.

The pattern is distributed but concentrated. The top five Benchmark families
contribute 39.5\% and 39.2\% of Z/Qwen events; removing them as a stress test
lowers the family-equal rates to 3.1\% and 2.9\%. A type-stratified internal
inspection also finds explicit omissions, residual category cues and unresolved
question qualifiers. The label sequence alone therefore does not establish that
the source value vanished.

\begin{figure}[t]
\centering
\includegraphics[width=\columnwidth]{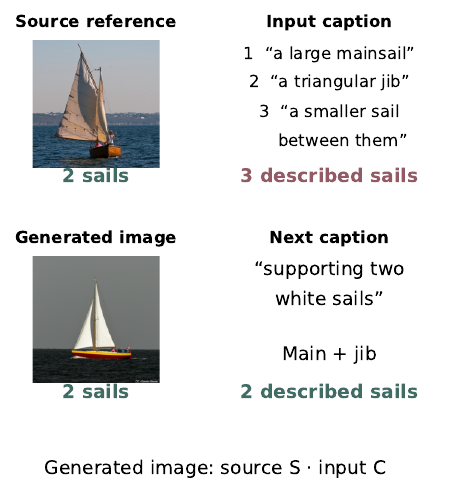}
\caption{Source agreement and input following differ. The source has two sails;
the saved input caption enumerates three; the generated image and next caption
have two. The image is therefore source-supported but conflicts with its input.
Source is a separate reference; only the last three panels are consecutive.}
\label{fig:sail_rewrite}
\end{figure}

Explicit contradictions form another route. Among conflicting-input opportunities,
local-C returns have family-equal rates of 67.4\% [50.7, 82.9] for Z-Image and
76.1\% [60.6, 90.5] for Qwen-Image in Benchmark Scenes, over 28 and 29 eligible
families. The smaller cohorts have corresponding rates of 50.0\% [21.4, 85.7] and
55.6\% [22.2, 88.9] in Anomalous Scenes, and 58.3\% [16.7, 100.0] and 63.3\%
[42.8, 88.3] in Captured Scenes (Table~\ref{tab:three_cohort_paths}). In the
reviewed sail-count window (Figure~\ref{fig:sail_rewrite}), the input caption
enumerates three sails; the image and subsequent caption have two, matching the
source. This is a source-aligned rewrite of conflicting input, without evidence
of intentional correction. A current source score alone does not identify the
route.

\subsection{RQ2: What Does Insufficient Caption Evidence Imply?}
\label{sec:rq2}
\begin{figure*}[t]
\centering
\includegraphics[width=\textwidth]{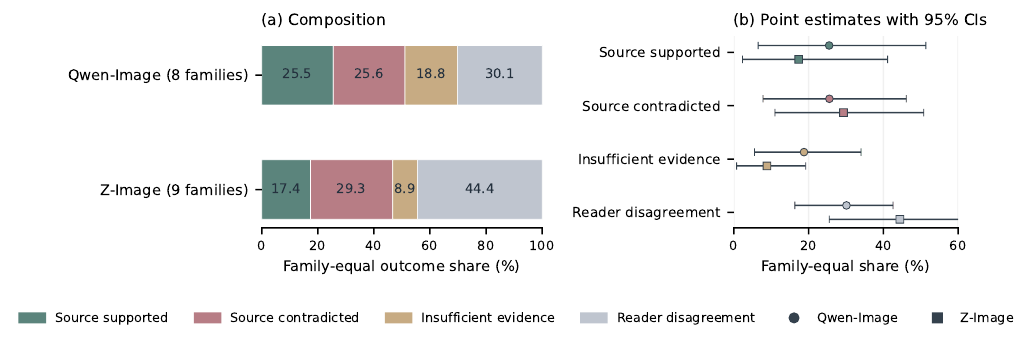}
\caption{Input U does not determine the observed reconstruction outcome. In a
source-question-defined detail subset, both evaluators support the context anchors
in the input caption and output image, and both assign U to the input detail.
Panel (a) first aggregates transitions within each family and then weights
families equally; panel (b) shows the same estimates with 95\% family-bootstrap
intervals. The Z/Qwen panels span nine/eight families. Transition counts are
dependent fact-level observations and therefore do not define the effective
sample size or a causal estimate of knowledge/prior contributions.}
\label{fig:detail_reconstruction}
\end{figure*}
A directly established fact and a reconstructable fact are different measurement
targets. To inspect this boundary, we define context anchors and local-detail
questions in 12 CAVE-derived scenes, using source annotations before computing
this contrast, after exploratory analysis of the corpus. The targets include
alignment, missing elements and label details; they are not rarity labels. We
retain transitions only when both readers support the context anchors in the input
caption and generated image.

Among inputs whose designated detail is U under both readers, Qwen-Image outputs
have family-equal S and C shares of 25.5\% [6.1, 49.8] and 25.6\% [7.5, 46.4];
Z-Image has 17.4\% [2.1, 39.6] and 29.4\% [11.8, 50.5]. Reader disagreement is
30.1\% [15.3, 43.5] and 44.4\% [27.4, 60.3], respectively, while U and
disagreement remain in the composition (Figure~\ref{fig:detail_reconstruction}).
Thus U is neither a deterministic failure prediction nor sufficient evidence that
an omission is harmless. Even when the context remains supported, the source
detail requires its own assessment.

Shared-omission controls further separate reconstruction from source-value
adherence. Four authored categories, three conditions (typical value, omitted
value, atypical value), four draws and two generators yield 96 images and 96
captions, with 384 logical reads. Both readers resolve concrete target colors in
all 32 omitted-condition images. Under the frozen strict color classes, 26/64
image-reader observations match the typical value, none matches the designated
atypical value, and 38 are mixed/other. Explicit atypical clauses yield 25 strict
matches. This establishes input-value sensitivity, not a prior-supplied fraction.

\begin{figure*}[t]
\centering
\includegraphics[width=\textwidth]{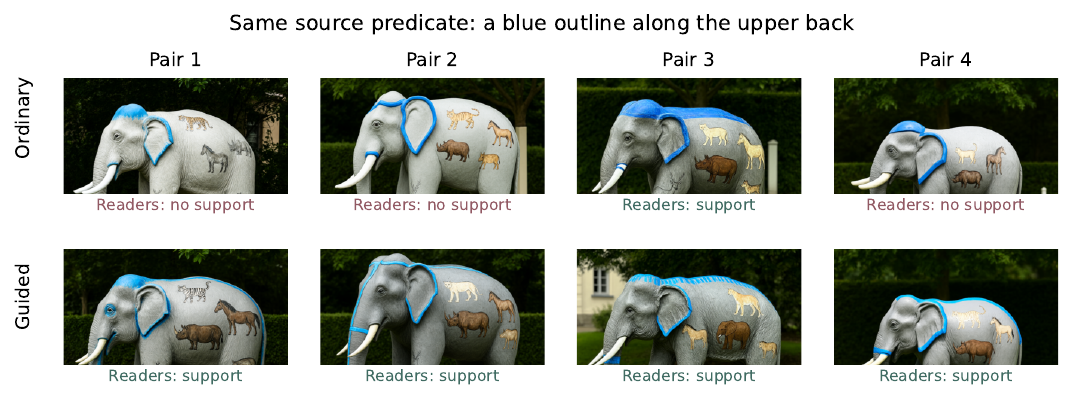}
\caption{Upper-body crops of four matched Qwen-Image checkpoint pairs. Each column
matches the seed across ordinary/guided descriptions; descriptions vary across
columns. Both readers' generic source judgments support all eight images.
Localized checks of the same blue upper-back predicate support one ordinary image
and all four guided images. These are repeats from one scene, not four scenes.}
\label{fig:binding_example}
\end{figure*}
A second control uses five minimal text-source pairs, two draws and both
generators over 20 rounds (1,600 artifacts, including 40 verified reused first
images). The shared base is fixed within each pair; only the source-value clause
differs. These source contrasts test strict adherence to supplied distinctions
rather than inferring preservation from one plausible reconstruction. At the final
caption, Qwen-Image chains have 60--65\% strict source-value support versus
80--85\% readable values across readers; Z-Image chains have 30\% versus
75--85\%. Readability alone would therefore describe a different capability.
Complete per-value curves, mixtures and partial digit/letter outcomes are
supplementary. Neither this contrast nor the omission controls uniquely separates
learned category knowledge from remaining context. They specify the extra evidence
needed before interpreting reconstruction success as preservation of a source
distinction.

\subsection{RQ3: What Changes in the Assessment of Repair?}
\label{sec:rq3}
Reconstructability is receiver-conditioned. Under one identical caption that omits
an elephant statue's upper-back outline, the fixed-caption control yields an
established readable target in 4/4 Z-Image samples and 0/4 Qwen-Image samples.
Adding an explicit target clause yields 4/4 for both. This identifies a
configured-receiver difference, not a unique internal cause or a general model
ranking.

The same-artifact grounding check changes the estimated intervention benefit.
Generic QA gives source-S to 31/32 reader observations of 16 elephant images. A
frozen target-existence/part/color read reports explicit target absence in six
images under both readers; 11 earlier S observations occur on them. In the Qwen
ordinary/guided comparison, generic support is 4/4 versus 4/4. Requiring an
established upper-back target, resolved part and readable blue-family hue gives
1/4 versus 4/4 under each reader: an estimated 0 versus 75 percentage-point
benefit (Figure~\ref{fig:binding_example}). All three changed baseline judgments
concern target absence; guided cases remain supported. This is a local
observer-protocol comparison, not independent human accuracy or population-wide
repair efficacy.

Finally, a repair experiment must identify what its intervention changed. The
three-checkpoint pilot/five-slot and eight-checkpoint follow-up/twelve-slot studies
contain 44 unique fact--draw input pairs. Twenty-two already have concordant
source-S in both description conditions; only six change from U to S, with scope
sensitivity in two bulb cases. The average guided-description effect is therefore
not an average omission-restoration effect. None of the 56 parent captions
byte-matches a natural-chain caption: these are re-description policy tests, not
interventions on exact histories.

The MCD comparison is also family-balanced. Conditional on source families in
which both readers detect a same-fact support loss, the family-equal shares with
nondecreasing raw source cosine are 76.4\% and 83.6\% in Benchmark Scenes, 77.8\%
and 64.7\% in Anomalous Scenes, and 100\% in both Captured Scenes cells
(Table~\ref{tab:three_cohort_paths}). This compares raw per-source scores, not
cumulative smoothing, and establishes complementary evidence rather than MCD error
or QA superiority. Shared-predicate MGG agreement is 72.5--85.4\%; exact-count
matching raises it to 89.2--97.5\%, showing why the evaluated predicate must be
matched.

\section{Discussion and Conclusion}
\paragraph{Interpreting preservation and repair.}
A compact caption can be an effective conditioning signal: a category name can
activate a generator's learned appearance distribution without listing every
attribute. An evidence gap is therefore compatible with successful
reconstruction. A supported context and a detail-U caption can precede either a
source-S or source-C image. Distinguishing source adherence from plausible
completion requires source contrasts; these observations do not isolate a learned
prior.

Controlled tests make the distinction actionable. A fixed caption can produce
different target realizations across generators. For the same generated artifacts,
grounding a source predicate to its intended part changes the estimated
intervention benefit. An intervention with little input-level contrast cannot test
omission repair. Reports should therefore name the manipulated input fact and
matched output predicate.

\paragraph{Scope and limitations.}
The natural long chains use one captioner and two configured image generators;
their native resolutions differ. The matched-image Kimi study is not a
cross-family long-chain replication. The facts and control contexts were explored
during development, and the five source-contrast contexts and two factorial
contexts are small independent pools. Source questions cover selected facts and
can carry referent qualifications; color equivalence and partial text readings
require an explicit rule. Reader agreement is not physical truth, and the reviews
contain discussed consensus without independent pre-adjudication labels.
Intervention descriptions change multiple properties, and some targets have
ceiling effects. We do not estimate full-artifact mutual information. The
TIFA-style control covers a 256-image Benchmark subset, uses automatic questions
and BLIP-Large, and lacks family-level intervals. Its counting score is far below
location, so the aggregate is sensitive to question taxonomy and VQA capability.
It measures endpoint answerability, not evidence continuity.

\paragraph{Conclusion.}
Source-correct reconstruction establishes an outcome, but leaves its transmission
history unresolved. Across three cohorts, fixed-fact histories expose the
distinction; detail-conditioned reconstruction tests show why an evidence gap
cannot itself diagnose failure. A TIFA-style endpoint score captures overall
answerability drift but not the intervening path. Grounded comparisons change a
specific repair judgment, while manipulation checks determine whether a comparison
tests omission repair. Preservation claims should name the source fact, available
evidence and outcome actually evaluated.

\label{page:main_end}
\clearpage
\section*{LLM Usage Statement}
We used the large language model (LLM) assistant OpenAI Codex for experimental
code development, data organization, figure preparation, and manuscript drafting
and checking. The authors are
responsible for the scientific claims, results, and final manuscript.
{\small
\bibliographystyle{ieeenat_fullname}
\bibliography{references}
}
\end{document}